\pdfoutput=1
\documentclass[conference]{IEEEtran}
\usepackage{amsmath}
\usepackage[T1]{fontenc}
\usepackage{newtxtext,newtxmath}
\usepackage{cite}
\usepackage{graphicx}
\usepackage{booktabs}
\usepackage{url}
\usepackage[hidelinks]{hyperref}
\graphicspath{{figures/}}

\newcommand{\pifive}{$\pi_{0.5}$}

\begin{document}

\title{Serving \texorpdfstring{\pifive{}}{pi0.5} on One Intel Arc Pro B70:\\ Accuracy, Latency and Moving Scenes}

\author{\IEEEauthorblockN{Marcin Spoczynski, Selvakumar Panneer, Alexander Heinecke}
\IEEEauthorblockA{Intel Corporation\\
\{marcin.spoczynski, selvakumar.panneer, alexander.heinecke\}@intel.com}}

\maketitle

\begin{abstract}
Vision-language-action (VLA) policies such as \pifive{} are reported on NVIDIA GPUs and evaluated with the world paused during inference. We ask whether one Intel Arc Pro B70 GPU can serve \pifive{} at published accuracy in real time, and what limits success on moving scenes. With vla.cpp's SYCL backend, graph replay and epilogue fusion, the engine answers in 52.8\,ms (p50, 10 denoise steps, BF16) and in 24.0\,ms with a hybrid of a FoldQuant W4A4 prefix and a 2-bit action expert. The RTX 5090 is a much faster card, with 2.9$\times$ the memory bandwidth, 2.5$\times$ the board power and FP8/FP4 tensor cores the B70 lacks; FlashRT on it takes 27.4/18.9/16.8\,ms in BF16/FP8/NVFP4 (protocols differ). Against FlashRT NVFP4 the hybrid has 1.4$\times$ higher latency at 1.7$\times$ lower energy per inference (rated-power proxy: 5.5 vs.\ 9.6\,J), less than every 5090 configuration (9.6--15.7\,J), and in the closed loop it meets the one-control-step deadline (p95 below 30\,ms). It reaches 98.1\% standard-LIBERO success over 2{,}000 episodes, non-inferior to openpi's published 96.85\% and to the same weights in BF16 on the same card (96.8\%), and 476--483 of 500 on LIBERO-10, where the same harness gives openpi 464 on an H100. The public \pifive{} LIBERO GGUF carries action statistics 0.46--0.84$\times$ as wide as those its weights were trained with; correcting them adds 15.0 points (95\% CI 10.0--20.2) on moving-object tasks. A privileged look-ahead oracle adds 6.6 points (1.9--11.6) on the fine-tuned checkpoint. The same B70s fine-tune the model and serve it unchanged: a two-frame student gains 5.6 points (1.5--9.8).
\end{abstract}

\begin{IEEEkeywords}
vision-language-action models, edge inference, SYCL, latency, robot learning, reproducibility
\end{IEEEkeywords}

\section{Introduction}

Generalist VLA policies~\cite{rt2,openvla,black2024pi0,pi05,gr00t,smolvla} map camera images, proprioception and an instruction to chunks of robot actions. Among the flow-matching models, \pifive{}~\cite{pi05} exceeds 96\% on LIBERO~\cite{libero,openpi}. Two habits behind such numbers do not carry over to deployment. The reference stacks (openpi~\cite{openpi}, FlashRT~\cite{flashrt}, TensorRT-based quantization~\cite{foldquant}) and published latencies are for NVIDIA GPUs. And simulation benchmarks run synchronously, with the world paused during inference. A deployed robot may have neither an NVIDIA GPU nor a world that waits.

We ask: \emph{can a single Intel Arc Pro B70 GPU serve a state-of-the-art VLA at published accuracy and real-time latency, and what limits success when inference latency meets moving scenes?} We serve \pifive{} with vla.cpp~\cite{vlacpp} on ggml's SYCL backend and evaluate on standard LIBERO and on VLALagBench~\cite{vlalagbench}, with paired episodes and confidence intervals.

\textbf{Contributions.}
\begin{itemize}
\item \emph{Systems and efficiency.} With graph-recordable attention, SYCL graph replay and epilogue fusion, one B70 serves \pifive{} in 52.8\,ms p50 at 10 steps in BF16, 28.6\,ms with FoldQuant W4A4 and an INT8 ViT, and 24.0\,ms with a W4A4 prefix and a 2-bit action expert tuned for the B70. The RTX 5090 is a much faster card (2.9$\times$ the bandwidth, 2.5$\times$ the rated power), and FlashRT on it takes 27.4/18.9/16.8\,ms in BF16/FP8/NVFP4 (protocols differ); the hybrid has 1.4$\times$ higher latency than NVFP4 at 1.7$\times$ lower energy per inference (rated-power proxy), uses less energy than every 5090 configuration at the success of the same weights in BF16, and meets the one-step deadline in the closed loop.\item \emph{Accuracy on standard LIBERO} against two published references, with a pre-stated non-inferiority margin, and a per-task LIBERO-10 comparison with openpi on an H100 (Sec.~\ref{sec:libero}).
\item \emph{A reproducibility hazard.} The public \pifive{} LIBERO GGUF for vla.cpp carries action statistics that do not match its weights. We measure the mismatch per dimension and its cost (+15.0 points when fixed), and describe a check that exposes it (Sec.~\ref{sec:norm}).
\item \emph{Where moving scenes fail and what recovers it.} A privileged look-ahead oracle recovers +6.6 points on the FT checkpoint (c) and +7.8 on the public GGUF (a), concentrated on plate and basket (Sec.~\ref{sec:dynamic}).
\item \emph{Train and serve on one platform.} Action-expert fine-tuning on one 8$\times$B70 node (about 3\,h per run), served by vla.cpp from the patched GGUF; a two-frame student gains +5.6 points (Sec.~\ref{sec:finetune}).
\end{itemize}

\section{Background and Related Work}

\textbf{VLA models.} RT-2~\cite{rt2} and OpenVLA~\cite{openvla} emit discretized action tokens from a VLM. $\pi_0$~\cite{black2024pi0} and \pifive{}~\cite{pi05} pair a PaliGemma VLM~\cite{paligemma} (SigLIP~\cite{siglip}, Gemma 2B~\cite{gemma}) with an action expert trained by flow matching~\cite{flowmatching} that integrates a chunk of future actions~\cite{act} in a few Euler steps. GR00T~\cite{gr00t}, SmolVLA~\cite{smolvla} and RLDX-1~\cite{rldx} follow this recipe; OFT~\cite{openvlaoft} and FAST~\cite{fast} trade decoding cost against quality.

\textbf{Inference stacks and quantization.} openpi~\cite{openpi} provides JAX and PyTorch servers; FlashRT~\cite{flashrt} replays CUDA graphs. vla.cpp~\cite{vlacpp} reimplements many VLAs on ggml~\cite{ggml}; its SYCL backend uses oneDNN~\cite{onednn} GEMMs and fused SDPA, and sycl-tla~\cite{sycltla} INT4 DPAS kernels for FoldQuant checkpoints. Smoothing~\cite{smoothquant} or rotating~\cite{quarot,spinquant} away outliers enables W8A8 and W4A4 inference; FoldQuantVLA~\cite{foldquant} provides W8A8 and W4A4 \pifive{} checkpoints with rotated activation quantization. In VLALagBench's released synchronous study on moving tasks on NVIDIA GPUs~\cite{vlalagrepo}, FlashRT FP8 holds BF16 success (+0.4 points), as does FoldQuant W4A4 through TensorRT on an RTX 3090 (+0.3/+0.4), while NVFP4 loses 3.4 [$-$5.4, $-$1.3] on an RTX PRO 4500 Blackwell.

\textbf{Latency and chunk execution.} Real-time chunking (RTC)~\cite{rtc} inpaints the new chunk toward the unexecuted part of the previous one; bidirectional decoding~\cite{bid} and PICES~\cite{pices} select among sampled chunks. VLALagBench~\cite{vlalagbench} injects latency into LIBERO tasks with moving objects.

\section{Problem Definition}
\label{sec:problem}

\textbf{Control and delay.} The simulator steps at 20\,Hz ($\Delta=50$\,ms). At step $t$ the policy receives $o_t$ (two $224\times224$ views, 8-D end-effector state, instruction) and returns a chunk $A_t=(a_t,\dots,a_{t+H-1})$, $H=10$ rows of a 50-row prediction. With inference latency $\ell$ the chunk arrives after $d$ control steps. Because a deadline is missed by the tail, we set $d=\lceil \ell_{95}/\Delta\rceil$ from the \emph{in-loop p95} latency. In \emph{synchronous} mode the world pauses ($d=0$). In \emph{lazy} mode the robot keeps executing the previous chunk for $d$ steps, so every executed action derives from an observation at least $d$ steps old. The robot executes $h$ rows per chunk ($h=5$) before requesting the next.

\textbf{Dynamics.} In the dynamic tasks a target moves at $v=0.001$\,m/s (static), the task's native 0.03--0.047\,m/s (moderate) or 0.1\,m/s (challenging); during the delay it moves $v d \Delta$ (1\,cm at 0.1\,m/s and $d=2$).

\textbf{Metric, pairing and parity.} The metric is task success. Compared configurations share initial states, object trajectories and policy seeds, so outcomes pair by episode. The dynamic benchmark has 4 families $\times$ 3 speeds $\times$ 40 paired episodes (480 per configuration); macro success averages families, and differences carry 95\% intervals from a cluster bootstrap over episodes, stratified by cell. For standard LIBERO we use Wilson intervals and exact McNemar tests for paired comparisons. We call a run \emph{non-inferior} to a published success rate $p_0$ if the lower 95\% Wilson bound of its pooled four-suite success is at least $p_0-\delta$, with margin $\delta=2$ points fixed in advance; published rates are treated as constants because their episode counts are small or unstated.

\textbf{Goal.} A deployment (hardware, stack, checkpoint, $h$) that (i) is non-inferior to published synchronous accuracy, (ii) keeps $d\le 2$ at 20\,Hz, preferably $d=1$ (in-loop p95 $<50$\,ms), and (iii) an account of which factors limit success on moving targets.

\section{System: \texorpdfstring{\pifive{}}{pi0.5} on One Arc Pro B70}
\label{sec:system}

\textbf{Reused vs.\ new.} We reuse vla.cpp~\cite{vlacpp}, FoldQuant~\cite{foldquant}, the VLALagBench harness~\cite{vlalagbench} and the openpi/LeRobot checkpoints. New are the B70 kernels and measurements, the statistics diagnosis, look-ahead instrumentation, two-frame input and B70 fine-tuning.

\textbf{Hardware.} The Arc Pro B70 is an Xe2 workstation GPU with 32\,GB GDDR6, 32 Xe cores and 256 XMX engines~\cite{b70datasheet}. Large BF16 GEMMs (8192$^3$, PyTorch XPU, two cards) reach 154.5--160.6\,TFLOP/s and reads 592--596\,GB/s (spec: about 183\,TFLOP/s at 2.8\,GHz, 608\,GB/s). The B70 compresses device memory, so constant data overstates bandwidth (8\,MB read: 7.3 vs.\ 15.4\,$\mu$s random); all our peak measurements use random data. A 4096$\times$4096$\times$16384 GEMM reaches 460--483\,TOP/s in INT4 (sycl-tla) and 252--264 in INT8 (oneDNN) as the clock drops to $\sim$1.7\,GHz under the power limit. We use 160\,TFLOP/s, 596\,GB/s, 470 (INT4) and 260\,TOP/s (INT8). Each policy server has its own card.

\textbf{Model and runtime.} The \pifive{} prefix runs SigLIP (27 layers, width 1152) over $2\times256$ image tokens, then Gemma 2B (18 layers, width 2048, MLP 16384, one KV head) over image and prompt tokens. The action expert (18 layers, width 1024, adaptive RMSNorm on the flow time) attends to the cached prefix K/V and integrates a 50$\times$32 chunk in 10 Euler steps. vla.cpp runs both as host-dispatched ggml graphs (oneDNN BF16 GEMMs and fused SDPA, fused elementwise nodes); Sec.~\ref{sec:latency} adds SYCL graph replay.

\textbf{Integer paths.} Load-time opt-ins give W8A8 GEMMs with per-token activation scales and, additionally, INT4 or 2-bit expert weights (W4A8, W2A8); the 2-bit format stores 2.25 bits per weight (2-bit codes plus power-of-two group and row scales) and is produced at load without calibration data. FoldQuant W4A4 files run INT4$\times$INT4 DPAS GEMMs from sycl-tla with the epilogue in registers.

\textbf{Correctness.} On identical frames, tokens and noise, vla.cpp with BF16 activations differs from LeRobot's~\cite{lerobot} FP32 PyTorch reference by $4.5\times10^{-3}$ mean relative L2, comparable to LeRobot BF16 vs.\ FP32 ($3.8\times10^{-3}$).

\section{Experimental Setup}
\label{sec:setup}

\textbf{Checkpoints.} (a) \emph{Public GGUF}: the 12.6\,GB F32 vla.cpp \pifive{} LIBERO file, converted from LeRobot's \texttt{pi05\_libero\_base} (a port of openpi's \texttt{pi05\_libero}) with LeRobot quantile statistics. (b) \emph{openpi stats}: the same weights with openpi's \texttt{pi05\_libero} statistics (8 tensors replaced). (c) \emph{FT}: LeRobot's \texttt{pi05\_libero\_finetuned\_quantiles\_v044}, converted by us; it carries the same statistics as (a), bit for bit, but its weights were fine-tuned with them. (d) FoldQuant W4A4, derived from openpi's \texttt{pi05\_libero} (the checkpoint of the H100 run in Table~\ref{tab:l10}) with openpi statistics and prompt. (e) \emph{Hybrid}: (d) with the 2-bit expert and normalization folds of Sec.~\ref{sec:latency}. As a same-weights reference we also serve openpi's \texttt{pi05\_libero} as a BF16 GGUF.

\textbf{Latency.} \emph{Engine latency} is \texttt{predict()} p50 on a synthetic request (2 views, 224\,px, 48-token prompt), 30 warm-up + 300 timed calls in one process. \emph{In-loop latency} is the per-request time logged during the LIBERO runs, with up to eight policy servers sharing one host. Energy: hwmon counter over 1{,}100 calls. NVIDIA: VLALagBench's released batch-1 data, end-to-end request latency over 20 warm-up + 500 timed in-process calls on recorded LIBERO requests~\cite{vlalagrepo}. We will release the code and the configuration behind every B70 number.

\textbf{Standard LIBERO.} VLALagBench harness, official initial states, 50 episodes per task, chunk 10, $h=5$, 10 denoise steps, checkpoints (c)--(e) and the BF16 reference; synchronous 0\,ms and lazy 100\,ms, 2{,}000 episodes each.

\textbf{Dynamic benchmark.} Basket (release onto a moving basket), cabinet (grasp from a moving cabinet), drawer (articulated, moving) and plate (set-down onto a moving plate), at the speeds of Sec.~\ref{sec:problem}; lazy mode, BF16 activations, $h=5$, 100\,ms injected latency ($d=2$, matching the in-loop p95 of 68--69\,ms). Evaluation episodes 0--39; training rollouts only from episodes 40--199.

\section{Results}
\label{sec:results}

\subsection{Latency and energy}
\label{sec:latency}

\begin{table}[t]
\centering
\caption{\pifive{} \texttt{predict()} p50 (ms) on one B70, default $\to$ optimized path (synthetic request, 30 warm-up + 300 calls, BF16, W8A8 and W4A8 pairs back to back on one GPU, W4A4 pairs from two sessions, hybrid: unfolded $\to$ folded; p95 within 0.9\,ms of p50), with the RTX 5090 reference (end to end on recorded requests~\cite{vlalagrepo}, a different protocol).}
\label{tab:latency}
\footnotesize\setlength{\tabcolsep}{2.1pt}
\begin{tabular}{@{}lccc@{}}
\toprule
Configuration (steps) & 10 & 5 & 3 \\
\midrule
vla.cpp BF16 & 57.6$\to$\textbf{52.8} & 44.5$\to$41.2 & 39.2$\to$36.9 \\
vla.cpp W8A8 & 41.1$\to$40.0 & 31.2$\to$30.7 & 27.2$\to$26.9 \\
vla.cpp W4A8 & 40.8$\to$39.2 & 31.0$\to$30.2 & 26.9$\to$26.6 \\
FoldQuant W4A4 & 42.8$\to$29.6 & 32.2$\to$23.9 & 27.9$\to$21.5 \\
W4A4 + INT8 ViT & 41.6$\to$28.6 & 31.2$\to$23.0 & 27.0$\to$20.8 \\
Hybrid: W4A4 + W2A8 expert & 24.7$\to$\textbf{24.0} & 20.8$\to$20.4 & 19.2$\to$19.1 \\
LeRobot PyTorch XPU, BF16 & 334.6 & -- & -- \\
\midrule
RTX 5090 FlashRT BF16/FP8/NVFP4 & \multicolumn{3}{l}{27.4 / 18.9 / 16.8 (10 steps)} \\
\bottomrule
\end{tabular}
\end{table}

\begin{figure}[t]
\centering
\includegraphics[width=\columnwidth]{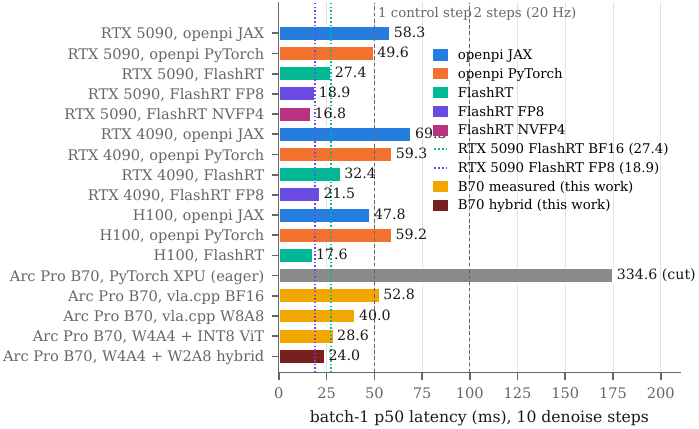}
\caption{Batch-1 \pifive{} latency, 10 steps. NVIDIA: VLALagBench's released in-process measurements~\cite{vlalagrepo}; RTX 5090: one pass. Dotted: RTX 5090 FlashRT. B70 bars: measured, optimized path (Table~\ref{tab:latency}); dark: W4A4 + W2A8 hybrid. Stacks and hosts differ.}
\label{fig:latency}
\end{figure}

\begin{table}[t]
\centering
\caption{RTX 5090 vs.\ Arc Pro B70: spec sheets~\cite{nvblackwell,rtx5090page,b70datasheet} and \pifive{} serving (10 steps, BF16 unless noted). Ratios are RTX 5090 / B70.}
\label{tab:spec}
\footnotesize\setlength{\tabcolsep}{1.6pt}
\begin{tabular}{@{}lrrr@{}}
\toprule
 & RTX 5090 & Arc Pro B70 & 5090/B70 \\
\midrule
Rated board power (W) & 575 & 230 & 2.5 \\
Memory bandwidth (GB/s) & 1792 & 608 & 2.9 \\
BF16 dense (TFLOP/s) & 209.5 & 183$^a$/160$^b$ & 1.1/1.3 \\
INT8 dense (TOP/s) & 838 & 367 & 2.3 \\
FP8 / FP4 dense (TFLOP/s) & 419/1676 & -- & -- \\
\pifive{} p50, BF16/best (ms) & 27.4$^c$/16.8$^e$ & 52.8$^d$/24.0$^f$ & 0.52/0.70 \\
p50 $\times$ rated power (J) & 15.7/9.6 & 12.1/5.5 & 1.3/1.7 \\
Measured energy (J) & -- & 6.1$^g$ & -- \\
Inferences/s per GB/s & .020/.033 & .069$^f$ & 0.30/0.49 \\
\bottomrule
\end{tabular}\\[2pt]
\parbox{\columnwidth}{\scriptsize $^a$Half the INT8 rate (not printed in the datasheet). $^b$Our large-GEMM measurement. $^c$FlashRT BF16, end to end on recorded requests. $^d$vla.cpp BF16, optimized, engine latency. $^e$FlashRT NVFP4. $^f$W4A4 + W2A8 hybrid, engine latency. $^g$W4A4 + INT8 ViT at 36.3\,ms. 5090 dense rates: 1/2 (FP4), 1/4 (INT8), 1/8 (FP8) and 1/16 (BF16) of its 3{,}352 sparse FP4 AI TOPS. B70: 230\,W for the Intel-branded card (partner cards 160--290\,W); no FP8 or FP4 path, which is why the 5090's latency ratio is below 1.}
\end{table}

\textbf{B70 vs.\ the RTX 5090.} The RTX 5090 is a much faster card: the B70 has 34\% of its memory bandwidth, 40\% of its rated power and 44\% of its dense INT8 rate, and no FP8 or FP4 tensor-core path (Table~\ref{tab:spec}). On the 5090 (one measurement pass, Fig.~\ref{fig:latency}) FlashRT takes 27.4\,ms in BF16, 18.9\,ms in FP8 and 16.8\,ms in NVFP4, end to end on recorded LIBERO requests. On the B70 the hybrid's engine latency is 24.0\,ms on one card, 1.14$\times$ lower than FlashRT BF16's; because the protocols differ, we also report the closed loop. In the synchronous standard-LIBERO runs of Sec.~\ref{sec:libero} the hybrid answers in 25.2--29.1\,ms p50 per suite (p95 28.8--29.7\,ms) while up to eight policy servers share one host, on par with the 27.4\,ms that FlashRT BF16 reaches in-process, and every suite meets the one-step deadline of Sec.~\ref{sec:problem} ($d=1$, p95 $<50$\,ms), also with 100\,ms of injected latency (p95 $\le$ 30.0\,ms). W4A4 + INT8 ViT (28.6\,ms) comes within 4\% of FlashRT BF16, and both are faster than openpi's own stacks on the RTX 5090 (49.6--58.3\,ms) and 4090 (59.3--69.3\,ms). FlashRT FP8 and NVFP4 remain 1.3$\times$ and 1.4$\times$ faster than the hybrid, and FlashRT BF16 1.9$\times$ faster than B70 BF16: the 5090 runs FP8 and FP4 on tensor cores (419 and 1{,}676\,TFLOP/s dense) that have no B70 counterpart, with 2.9$\times$ the bandwidth, and FlashRT replays a fully fused CUDA graph. Per GB/s of bandwidth, the hybrid delivers 3.4$\times$, 2.3$\times$ and 2.1$\times$ more inferences per second than FlashRT BF16, FP8 and NVFP4. Latency times rated board power, an energy proxy that uses rated power, not measured draw, gives 5.5\,J per inference for the hybrid (6.6\,J for W4A4 + INT8 ViT, 12.1\,J in BF16) vs.\ 15.7\,J (FlashRT BF16), 10.9\,J (FP8) and 9.6\,J (NVFP4) on the 5090: the hybrid uses 2.9$\times$, 2.0$\times$ and 1.7$\times$ less energy per inference. On the board's energy counter, W4A4 + INT8 ViT at an earlier 36.3\,ms drew 168.6\,W (idle 49.1\,W), 6.1\,J per call; to match 6.1\,J, the 5090 would have to average below 224\,W (39\% of its rating) running FlashRT BF16 (the hybrid's and the 5090's draw were not measured). The B70 gets its speed from INT4 and 2-bit weights rather than FP8, so we check accuracy on the B70 itself: the hybrid keeps the success of the same weights in BF16 (Sec.~\ref{sec:libero}). FoldQuant's own TensorRT W4A4 path takes 109.9\,ms on the 5090, which lacks an INT4 tensor-core path, against 29.6\,ms for the same W4A4 model on the B70 (3.7$\times$; protocols differ). In the closed loop default BF16 takes 59.6--60.2\,ms p50 (68--69\,ms p95) at 10 steps ($d=2$), and 5 steps (55.4\,ms p95) do \emph{not} reliably give $d=1$; the hybrid gives $d=1$ at 10 steps.

\textbf{Where the time goes, and fusion.} On the default path every quantized configuration takes 41--43\,ms at 10 steps whatever its bit width. (i) Attention runs as three oneDNN primitives (QK$^\top$, softmax, PV) instead of oneDNN Graph SDPA, which cannot be recorded into a SYCL graph. (ii) The whole denoising loop is captured once as a SYCL graph and replayed, halving host gaps ($\sim$4 $\to$ $\sim$2\,ms). (iii) In BF16, gated residuals, residual adds and RMSNorm scaling become GEMM post-ops, and GEGLU becomes two GEMMs with GELU and multiply epilogues. (iv) A faster FoldQuant activation quantizer halves activation-quantization time (9.6 $\to$ 4.8\,ms per call) with byte-identical codes. With retuned GEMM tiles, a bit-identical faster GELU and shorter prefetch, W4A4 gains 13.2\,ms at 10 steps (29.6\,ms) and with INT8 ViT takes 28.6\,ms, BF16 4.8\,ms, W8A8/W4A8 1.1/1.7\,ms (Table~\ref{tab:latency}); actions differ from the default path by $\sim$10$^{-3}$ (W4A4) and $\sim$10$^{-4}$ (BF16) mean absolute.

\textbf{A 2-bit action expert.} The expert runs 10 times per call on about ten rows, so its GEMMs are bound by weight reads. Following vla.cpp's W2A8 expert path~\cite{vlacppw2}, the hybrid keeps the FoldQuant W4A4 prefix and INT8 ViT and quantizes the expert to 2-bit weights with INT8 activations (W2A8) at load, halving its weight reads. For the B70 we split K by XVE count, use 16-row blocks and 128-register kernels, quantize activations inside the o and down GEMMs from a row maximum passed forward by the producer, and run expert attention on XMX in 32-key chunks. Pre-reordered blocked INT8 weights for the ViT o and fc2 GEMMs and a fused LayerNorm + INT8 quantizer trim the ViT. This hybrid takes 24.7/20.8/19.2\,ms at 10/5/3 steps (24.7--24.9\,ms on four cards); its actions are closer to a BF16 reference than W4A4's, whose expert is W4A4 (cosine 0.996 vs.\ 0.960 on one fixed input). Two folds then remove most of the expert's normalization kernels: the per-step modulation moves into the epilogues of the neighbouring GEMMs, and the adaptive RMSNorm with its INT8 quantizer moves into its producer and consumer GEMMs (340 of 360 launches per call removed), using row statistics left by the previous GEMM and a saturating scale, its row maximum times a margin of 3, instead of the exact maximum. The folded hybrid takes 24.0/20.4/19.1\,ms, whatever the margin.

\subsection{Standard LIBERO}
\label{sec:libero}

\begin{table}[t]
\centering
\caption{Standard LIBERO success (\%) on one B70: FT checkpoint (c), FoldQuant W4A4 (d) and the W4A4 + W2A8 hybrid (e).}
\label{tab:libero}
\footnotesize\setlength{\tabcolsep}{1.5pt}
\begin{tabular}{@{}lcccccccc@{}}
\toprule
 & openpi & LeRobot & \multicolumn{2}{c}{B70, FT (c)} & \multicolumn{2}{c}{B70, W4A4 (d)} & \multicolumn{2}{c}{B70, hybrid (e)} \\
Suite & pub. & pub. & 0\,ms & 100\,ms & 0\,ms & 100\,ms & 0\,ms & 100\,ms \\
\midrule
Spatial & 98.8 & 97.0 & 98.4 & 98.2 & 97.8 & 98.6 & 99.0 & 97.4 \\
Object & 98.2 & 99.0 & 98.4 & 97.4 & 99.2 & 99.4 & 98.6 & 98.8 \\
Goal & 98.0 & 98.0 & 97.6 & 98.4 & 96.6 & 99.0 & 98.2 & 97.2 \\
LIBERO-10 & 92.4 & 96.0 & 90.0 & 94.2 & 95.2 & 95.8 & 96.6 & 96.0 \\
\midrule
Mean & 96.85 & 97.5 & 96.1 & 97.0 & 97.2 & 98.2 & 98.1 & 97.3 \\
\bottomrule
\end{tabular}
\\[2pt]
\parbox{\columnwidth}{\scriptsize B70: 500 episodes per cell, official initial states. Wilson 95\% intervals of the means, 0/100\,ms: (c) [95.2, 96.9]/[96.2, 97.7], (d) [96.4, 97.8]/[97.5, 98.7], (e) [97.4, 98.6]/[96.6, 98.0]. openpi: \texttt{pi05\_libero}~\cite{openpi}. LeRobot: published for the sibling checkpoint \texttt{pi05\_libero\_finetuned\_v044} (we serve its quantile-normalized variant \texttt{\_quantiles\_v044}), 10 episodes per task~\cite{lerobotpi05}.}
\end{table}

Pooled over 2{,}000 episodes the FT checkpoint reaches 96.1\% synchronously and 97.0\% with 100\,ms of lazy latency (Table~\ref{tab:libero}). Against openpi's 96.85\% both runs are non-inferior at $\delta=2$ (lower bounds $\ge$ 94.85). Against LeRobot's 97.5\% only the lazy run is (synchronous lower bound 95.2 vs.\ 95.5). LIBERO-10 is weaker: with policy seed 7 it reaches 90.0\% [87.1, 92.3] synchronously, below openpi's 92.4\%, LeRobot's 96.0\% (10 episodes per task, so not like-for-like) and the same-harness openpi run on an H100 (92.8\%, 464/500; difference $-$2.8, Newcombe CI $-$6.3 to +0.7). A LIBERO-10 replicate with policy seed 11 reaches 93.2\% [90.6, 95.1]; pooled over both seeds, 91.6\% [89.7, 93.2], consistent with openpi.

\begin{table}[t]
\centering
\caption{LIBERO-10 per task, synchronous, successes out of 50 (official initial states). H100: VLALagBench's released runs~\cite{vlalagbench,vlalagrepo}.}
\label{tab:l10}
\footnotesize\setlength{\tabcolsep}{2.4pt}
\begin{tabular}{@{}lrrrrrrrrrrr@{}}
\toprule
Task & 0 & 1 & 2 & 3 & 4 & 5 & 6 & 7 & 8 & 9 & $\Sigma$ \\
\midrule
H100 openpi \pifive{} & 46 & 50 & 48 & 48 & 49 & 48 & 45 & 50 & 31 & 49 & 464 \\
H100 GR00T N1.7 & 45 & 49 & 48 & 49 & 45 & 48 & 43 & 47 & 30 & 42 & 446 \\
B70 W4A4 (d) & 47 & 50 & 49 & 50 & 48 & 49 & 48 & 50 & 39 & 46 & 476 \\
B70 hybrid (e) & 49 & 50 & 49 & 49 & 50 & 50 & 49 & 50 & \textbf{43} & 44 & \textbf{483} \\
B70 FT (c), seed 7 & 47 & 50 & 49 & 46 & 48 & 48 & 42 & 46 & 25 & 49 & 450 \\
B70 FT (c), seed 11 & 47 & 49 & 50 & 50 & 49 & 48 & 46 & 50 & 31 & 46 & 466 \\
\bottomrule
\end{tabular}
\end{table}

\textbf{Per-task LIBERO-10 vs.\ NVIDIA.} Table~\ref{tab:l10} compares synchronous per-task successes with VLALagBench's H100 runs of the same openpi checkpoint and of GR00T N1.7. Task~8, \emph{put both moka pots on the stove}, is the hardest task on the H100 as well (openpi 31/50, GR00T 30/50), so its low success is a property of the policy and task, not of the B70. FoldQuant W4A4 on the B70 is on par with the H100 openpi run overall (476 vs.\ 464) and scores equal or higher on 8 of the 10 tasks (moka pots 39 vs.\ 31), although no single per-task difference is significant after correction for ten tasks. The hybrid (e) reaches 483 (equal or higher on 9 of 10 tasks) and 476--480 in five further runs (unfolded build, other margins, earlier builds); the same weights in BF16 reach 466 on the B70, against 464 on the H100. The difference to the H100 is concentrated in two tasks. On task~8 the hybrid succeeds in 41--45 of 50 episodes in all six runs (H100 31, B70 BF16 32), a gain of the quantized checkpoint that we do not attribute to the card. On task~9 it succeeds in 41--46 (H100 49); B70 BF16 and W4A4 both score 46 there, so about 3 of these episodes are already absent with the same weights in BF16 on the B70 and are not caused by quantization. The H100 runs used batched serving, ours single requests. The FT checkpoint (c) reaches 450 and 466 with two policy seeds (seed-7 deficit in tasks 3, 6, 7 and 8).

\textbf{FoldQuant W4A4.} The W4A4 file (d) reaches 97.2\% [96.4, 97.8] synchronously and 98.2\% [97.5, 98.7] with 100\,ms lazy latency (Table~\ref{tab:libero}; default path, 42.8\,ms engine latency, whose actions the optimized path changes by $\sim$10$^{-3}$ mean absolute), non-inferior to openpi's 96.85\% and to LeRobot's 97.5\% at $\delta=2$, and 95.2/95.8\% on LIBERO-10.

\textbf{Hybrid.} The folded hybrid (e) reaches 98.1\% [97.4, 98.6] synchronously (1{,}962/2{,}000; Table~\ref{tab:libero}), non-inferior to both references at $\delta=2$. We ran saturation margins 2, 3 and 4 once each (97.4\%, 98.1\%, 97.55\%); all three are non-inferior, their spread lies within one run's interval, and we use 3 without claiming it is better. With 100\,ms of latency it reaches 97.35\% [96.6, 98.0] (1{,}947/2{,}000), also non-inferior; the unfolded 24.7\,ms build reaches 97.8\% and 97.7\%. The same weights in BF16 on the B70 reach 96.8\% [95.9, 97.4] synchronously and 97.2\% with 100\,ms, at 56--60\,ms p50 in the loop: the hybrid runs are +0.65 to +1.35 points above it at half the latency, so the 4-bit prefix, the 2-bit expert and the folds cost no success.

\subsection{A normalization mismatch in the public checkpoint}
\label{sec:norm}

\begin{table}[t]
\centering
\caption{Checkpoint and serving fixes on the dynamic benchmark (480 paired episodes per row, lazy 100\,ms). $\Delta$ paired against the public GGUF in the same job (61.7/61.9\% macro, drawer 34/36\%; mean shown); stratified cluster bootstrap CIs.}
\label{tab:norm}
\footnotesize\setlength{\tabcolsep}{2.4pt}
\begin{tabular}{@{}lrrr@{}}
\toprule
Configuration & Macro & Drawer & $\Delta$ [95\% CI] \\
\midrule
(a) Public GGUF (LeRobot stats) & 61.8 & 35 & -- \\
(b) + openpi stats (8 tensors) & 76.9 & 53 & +15.0 [10.0, 20.2] \\
(b) + openpi prompt & 76.5 & 62 & +14.6 [9.8, 19.4] \\
(a) + openpi prompt only & 62.1 & 22 & +0.2 [$-$4.2, 4.6] \\
(c) FT ckpt, 10 steps, 100\,ms & \textbf{80.0} & 65 & +18.3 [13.1, 22.9] \\
(c) FT ckpt, 5 steps, 50\,ms$^\dagger$ & 78.5 & 61 & +16.9 [11.9, 21.7] \\
\bottomrule
\end{tabular}\\[2pt]
\parbox{\columnwidth}{\scriptsize $^\dagger$Optimistic: in the loop, 5 steps has p95 55.4\,ms, i.e. $d=2$ for part of the requests.}
\end{table}

\begin{table}[t]
\centering
\caption{Action range width (q99$-$q01): public GGUF / openpi statistics.}
\label{tab:normstats}
\footnotesize\setlength{\tabcolsep}{3.2pt}
\begin{tabular}{@{}lccccccc@{}}
\toprule
Action dim & x & y & z & roll & pitch & yaw & grip \\
\midrule
Range ratio & 0.74 & 0.81 & 0.84 & 0.62 & 0.73 & 0.46 & 0.96 \\
\bottomrule
\end{tabular}

\end{table}

The public \pifive{} LIBERO GGUF for vla.cpp (\texttt{vrfai/pi05-libero-gguf}) reproduces its PyTorch source within BF16 error (Sec.~\ref{sec:system}), yet it underperforms. On the near-static drawer it succeeded in 45--58\% of episodes in every run, against 96\% for openpi on the same cell in the same harness; on the cabinet the two agreed (98\% vs.\ 97.5\%). The cause is the quantile statistics baked into the file. They are LeRobot's, whereas the weights descend from openpi's \texttt{pi05\_libero}, which was trained with openpi's wider statistics. Table~\ref{tab:normstats} compares the two sets: the public ranges are 0.46--0.84$\times$ as wide on the six arm dimensions and 0.96$\times$ on the gripper, so de-normalized arm actions come out too small. Replacing only these eight tensors raises macro success by 15.0 points (Table~\ref{tab:norm}); changing the prompt alone has no effect. The FT checkpoint, whose weights were fine-tuned \emph{with} the LeRobot statistics, gains 18.3 points. Parity checks could not reveal the defect, because their reference shares the same statistics. We describe two checks that would have exposed the mismatch: compare a converted checkpoint's normalization statistics with those of the training run (Table~\ref{tab:normstats}) rather than with the source framework's export, and validate it in the closed loop against a published success rate.

\subsection{Dynamic scenes: where success is lost}
\label{sec:dynamic}

\begin{figure}[t]
\centering
\includegraphics[width=0.76\columnwidth]{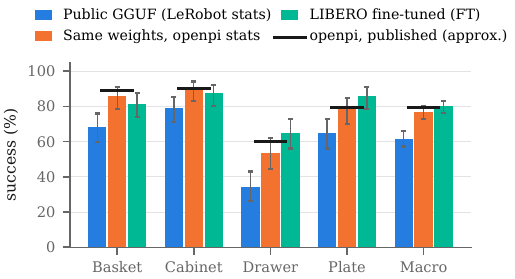}
\caption{Dynamic benchmark, lazy 100\,ms, 120 episodes per family and configuration, Wilson 95\% intervals. Black ticks: published openpi \pifive{} (JAX, lazy 100\,ms, 200 episodes per point); its moderate cell is approximated by the mean of the 0.025 and 0.05\,m/s points.}
\label{fig:dynamic}
\end{figure}

\begin{figure}[t]
\centering
\includegraphics[width=0.76\columnwidth]{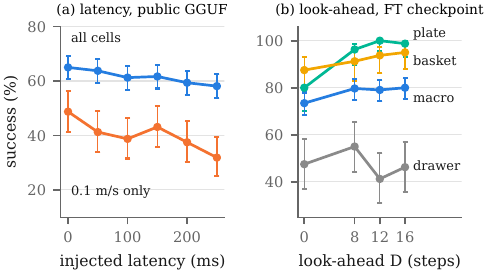}
\caption{(a) Injected-latency sweep on the public GGUF, checkpoint (a), 480 paired episodes per point (all cells) and 160 (0.1\,m/s). (b) Privileged look-ahead on the FT checkpoint, moving cells only (320 paired episodes per point for macro, 80 per family); camera views re-rendered with moving objects shifted $D$ control steps ahead. Wilson 95\% intervals.}
\label{fig:motion}
\end{figure}

With the FT checkpoint the B70 reaches 80.0\% macro success, and 79.0\% in an independent replicate. This agrees at the macro level with the published openpi model, approximated on the same cells at about 79.6\% (Fig.~\ref{fig:dynamic}), while single cells differ because the checkpoints do: the reference uses openpi's JAX weights, we serve the LeRobot fine-tune (c). The largest difference is basket at the static speed (26/40 and 29/40 episodes in the two replicates; openpi 92.5\%). The same policy does better on basket at 0.1\,m/s and the cell repeats across replicates, so it is a property of checkpoint (c), not of latency or the accelerator. Failures concentrate at 0.1\,m/s (53--62\% vs.\ 89--92\% at the static and moderate speeds); drawer at 0.1\,m/s succeeds in 15--17.5\% of episodes, as in the published model (19.5\%).

\textbf{Latency is a weak lever, on the evidence we have.} On the public GGUF, sweeping injected latency from 0 to 250\,ms lowers success from 65.0 to 58.1\% (about 2.7 points per 100\,ms), and fast objects from 49\% to 32\% (Fig.~\ref{fig:motion}a); no pairwise difference is individually significant at $n=480$ (removing the full 100\,ms: +3.7 [$-$0.2, +8.1]). On the FT checkpoint, 5 steps at 50\,ms scores 1.5 points \emph{below} 10 steps at 100\,ms (Table~\ref{tab:norm}). Down to 3 steps, fewer denoise steps cost no accuracy on the public GGUF.

\textbf{Look-ahead helps plate and basket, not drawer.} To test whether a single frame hides the motion the policy needs, we re-render the camera views at each request with every moving object shifted by its scheduled displacement $D$ steps ahead; the robot, proprioception and physics are untouched and the simulator state is restored bit-exactly. On the FT checkpoint (Fig.~\ref{fig:motion}b) all three horizons raise moving-cell macro success from 73.4\%: $D=8$ +6.2 [+0.9, +11.6], $D=12$ +5.6 [+0.9, +10.3], $D=16$ +6.6 [+1.9, +11.6]. Plate rises from 80\% to 99--100\% and basket from 88\% to 95\%; drawer does not respond. On the public checkpoint $D=16$ adds +7.8 [+1.9, +13.7]. Even with privileged future views, 20\% of moving-cell episodes fail. Drawer failures stem from neither latency nor missing motion information.

\section{Fine-Tuning on the B70: Train and Serve on One Platform}
\label{sec:finetune}

The B70s that serve \pifive{} can also fine-tune it. We train the action expert (693\,M parameters: the Gemma-300M expert and the action and time projections; PaliGemma frozen) with \pifive{}'s flow-matching loss in LeRobot on PyTorch XPU, using 8-rank data parallelism over xccl on the eight B70s of one node: BF16 model with FP32 master weights, gradient checkpointing, AdamW (lr $2.5\times10^{-5}$, 200 warm-up steps, cosine to 10\%), 1{,}500 steps of 192 samples ($\approx$1.2 epochs), 23.8\,GB peak per card. A run takes about 3\,h of wall-clock, i.e.\ about 24 B70-hours. A short conversion script writes the 380 trained tensors into the serving GGUF (vision tower byte-identical), and vla.cpp serves the patched file unchanged.

\textbf{Data.} A frozen policy (BF16, $h=5$, lazy 100\,ms, policy seed 11) runs on dynamic-benchmark episodes 40--199 of all 12 cells (1{,}920 episodes); evaluation uses episodes 0--39. Successful episodes are kept, and each step's observation is re-rendered from the recorded simulator state. \emph{Cell balancing} weights every family$\times$speed cell equally. The \emph{two-frame} input adds the agent view from $k=5$ steps (250\,ms) earlier in \pifive{}'s third image slot, which the base model masks as an empty camera, so object velocity becomes observable. The \emph{teacher} is the frozen policy with the privileged look-ahead of Sec.~\ref{sec:dynamic} ($D=12$ on the public GGUF, $D=16$ on FT); its successes are relabeled with the true current views.

\begin{table}[t]
\centering
\caption{Fine-tuning arms vs.\ their paired base (dynamic benchmark, lazy 100\,ms, 10 steps, 480 paired episodes per arm, one training run each). Data: successful training episodes out of 1{,}920.}
\label{tab:ft}
\footnotesize\setlength{\tabcolsep}{2.0pt}
\begin{tabular}{@{}lrrrl@{}}
\toprule
Arm (data) & Data & Base & Arm & $\Delta$ [95\% CI] \\
\midrule
\multicolumn{5}{@{}l}{\emph{Public GGUF (a), mis-scaled statistics}} \\
Two-frame student, own rollouts & 1{,}168 & 63.1 & \textbf{68.8} & \textbf{+5.6 [1.5, 9.8]} \\
Self-imitation, eval seed 7 & 1{,}168 & 62.7 & 62.7 & +0.0 [$-$4.0, 4.2] \\
Self-imitation, eval seed 13 & 1{,}168 & 63.1 & 64.4 & +1.2 [$-$2.7, 5.2] \\
Self-imitation, cell-balanced & 1{,}168 & 62.1 & 64.0 & +1.9 [$-$1.9, 5.8] \\
Two-frame, $D{=}12$ teacher & 1{,}275 & 63.1 & 58.8 & $-$4.4 [$-$9.0, 0.4] \\
\midrule
\multicolumn{5}{@{}l}{\emph{FT checkpoint (c); both arms cell-balanced}} \\
Two-frame student, own rollouts & 1{,}507 & 79.0 & 80.6 & +1.7 [$-$1.9, 5.2] \\
Two-frame, $D{=}16$ teacher & 1{,}620 & 79.0 & 62.3 & $-$16.7 [$-$21.3, $-$11.9] \\
\bottomrule
\end{tabular}
\end{table}

\textbf{Results.} Giving the policy a second frame and fine-tuning it on its own successful rollouts raises success by +5.6 points [+1.5, +9.8] over its paired base on the public GGUF (one run; Table~\ref{tab:ft}). On the FT checkpoint the same recipe gives +1.7 [$-$1.9, +5.2]: the gain shrinks on the stronger, correctly normalized policy, so part of it may compensate for the mis-scaled actions, but the pipeline does not degrade a well-trained model. Self-imitation without the second frame is neutral to slightly positive (+0.0 to +1.9). The third view costs latency: in the loop the two-frame students take 76--77\,ms p50 (83--85\,ms p95) vs.\ 60 (69)\,ms for the base, still within $d=2$.

\textbf{What does not work: cloning a privileged teacher.} Distilling the look-ahead teacher by behaviour cloning hurts: $-$16.7 points [$-$21.3, $-$11.9] on the FT checkpoint, at every speed including static cells (92\% $\to$ 78\%), and $-$4.4 [$-$9.0, +0.4] with the weaker teacher on the public GGUF. The control student, trained identically, is neutral, so the damage comes from the labels: the teacher acts on a scene shifted by $vD\Delta$ (up to 8\,cm at 0.1\,m/s) that the student never sees; one run per arm does not isolate why static cells drop too.
\section{Discussion and Limitations}
\label{sec:discussion}

\textbf{Larger models.} Larger VLAs fit as well: RLDX-1.1~\cite{rldx11,rldx} loads on one B70 (14.4\,GB peak) and runs at 175\,ms p50 in eager BF16 PyTorch XPU on a shared card.

\textbf{Limitations.} (i) One model family and accelerator; NVIDIA numbers come from other hosts and stacks, and the energy comparison uses rated board power. (ii) Identical reruns moved the dynamic macro by about 3 points, so we rely on paired designs; standard LIBERO ran once per condition, plus a second LIBERO-10 seed. (iii) Dynamic episodes 0--39 served for model selection; there is no untouched test split. (iv) Each fine-tuning arm is one training run evaluated once (self-imitation: two evaluation seeds). (v) The folded hybrid has one standard-LIBERO run per margin and latency; its dynamic-benchmark and 5- and 3-step success were not measured.

\section{Conclusion}

The RTX 5090 is a much faster card than the Arc Pro B70, with 2.9$\times$ the memory bandwidth, 2.5$\times$ the rated board power and FP8/FP4 tensor cores. A single 230\,W B70 serves \pifive{} with 24.0\,ms engine latency using a FoldQuant W4A4 prefix and a 2-bit action expert: 1.4$\times$ the latency of FlashRT NVFP4 on the 5090 at 1.7$\times$ lower energy per inference (protocols differ), and it meets the one-control-step deadline in every LIBERO suite (p95 below 30\,ms). It reaches 98.1\% synchronous standard-LIBERO success, non-inferior to openpi's published rate and to the same weights in BF16 on the same card (96.8\%), and 476--483 of 500 on LIBERO-10, where the same harness gives openpi 464 on an H100. By a rated-power proxy it uses 5.5\,J per inference against 9.6--15.7\,J for every 5090 configuration. Data collection, fine-tuning and serving run on one platform, and a two-frame student trained this way gains 5.6 points on moving-object tasks.
\vspace{3pt}\noindent{\scriptsize\textbf{Notices and disclaimers.} Performance varies by use, configuration and other factors. Learn more at www.intel.com/PerformanceIndex. Performance results are based on testing as of the date shown and may not reflect all publicly available updates. No product or component can be absolutely secure. Your costs and results may vary. Intel technologies may require enabled hardware, software or service activation. NVIDIA GPU results are taken from published third-party measurements~\cite{vlalagrepo} and were not reproduced by the authors. Intel configuration (tested by Intel, December 2026): 2$\times$ Intel Xeon Platinum 8580, 1\,TB memory, 8$\times$ Intel Arc Pro B70 32\,GB (one GPU per latency measurement), Rocky Linux 10.2, Linux kernel 7.2, Intel compute runtime 26.44.40734.8, Intel oneAPI DPC++/C++ Compiler 2026.0.0, vla.cpp SYCL backend with the changes described in this paper. \textcopyright{} Intel Corporation. Intel, the Intel logo, Arc and Xeon are trademarks of Intel Corporation or its subsidiaries. Other names and brands may be claimed as the property of others.\par}

\def\IEEEbibitemsep{0pt plus .5pt}
\let\oldthebibliography\thebibliography
\renewcommand{\thebibliography}[1]{\oldthebibliography{#1}\fontsize{7.5}{8.8}\selectfont}
\bibliographystyle{IEEEtran}
\bibliography{refs}

\end{document}